\documentclass[runningheads]{llncs}

\usepackage[T1]{fontenc}
\usepackage{newtxtext}
\usepackage[varvw]{newtxmath}
\usepackage{graphicx}
\usepackage{xcolor}
\usepackage{url}
\usepackage{hyperref}
\usepackage{booktabs}
\usepackage{threeparttable}

\hypersetup{
    colorlinks=true,
    linkcolor=blue,
    citecolor=blue,
    urlcolor=blue
}
\usepackage{enumitem}

\begin{document}

\title{
Does Difficulty Survive Rewording? Formulation Sensitivity of LLM Difficulty Representations
}
\titlerunning{Formulation Sensitivity of LLM Difficulty}

\author{Riccardo Lunardi\inst{1}\orcidID{0009-0001-5550-317X} \and
Stefano Civelli\inst{2}\orcidID{0009-0003-4982-9565} \and
Kevin Roitero\inst{1}\orcidID{0000-0002-9191-3280} \and
Gianluca Demartini\inst{2}\orcidID{0000-0002-7311-3693}}

\institute{University of Udine, Italy \\
\email{\{riccardo.lunardi,kevin.roitero\}@uniud.it} \and
The University of Queensland, Australia \\
\email{\{s.civelli,g.demartini\}@uq.edu.au}}

\maketitle
\setcounter{footnote}{0}

\begin{abstract}
Large language models (LLMs) have been shown to encode information about the difficulty of the problems they process. However, it remains unclear whether these representations capture the difficulty of the underlying problem or are sensitive to how that problem is formulated. In this work, we investigate the robustness of difficulty representations in LLMs under meaning-preserving paraphrases. Using 3,975 mathematical questions from the AMC subset of the Easy2Hard benchmark, we generate ten paraphrases per problem and train linear probes on layer-wise representations from eight instruction-tuned LLMs to predict ground-truth difficulty. We evaluate probe generalization across original and paraphrased formulations of the same problems. Our results show that difficulty remains decodable across formulations but is not formulation-invariant, despite the underlying problem remaining unchanged. We further investigate this sensitivity through semantic and lexical similarity, accuracy, and controlled benchmark exposure through fine-tuning. These findings imply that difficulty estimates derived from canonical benchmark wording may not carry over to differently worded requests, so difficulty-aware evaluation should be tested across formulations.

\end{abstract}

\section{Introduction}
\label{sec:introduction}

Benchmark-based evaluation generally treats an item's wording as a means of assessing whether a model has learned the relevant concept or can solve the underlying reasoning problem~\cite{liu-etal-2024-ecbd}. For large language models (LLMs), however, seemingly innocuous changes to a benchmark can alter both absolute performance and model rankings~\cite{lunardi2025robustness}. For example, changes in prompt format and benchmark presentation can substantially affect leaderboard outcomes~\cite{alzahrani-etal-2024-benchmarks}, while differences in writing style can systematically increase or decrease model performance across tasks and model families~\cite{truong-etal-2025-persona}. These findings support the idea that a benchmark question's observed difficulty can depend on how it is written.

Recent work provides a way to investigate this problem beyond answer accuracy. Easy2Hard-Bench~\cite{ding2024easyhardbench} (E2H) associates individual problems with continuous difficulty estimates derived from human or model performance data. Using these labels, prior work has shown that human-annotated problem difficulty can be linearly decoded from LLM residual activations across layers and model scales~\cite{lugoloobi2025llmsencodedifficultproblems}. Subsequent work found that this signal also transfers across languages~\cite{civelli-etal-2026-shared}. Together, these findings show that problem difficulty can be recovered from LLM representations across model scales and languages.

Cross-lingual transfer does not establish invariance to formulation. Translation changes the language while preserving much of a problem's structure, whereas paraphrasing can selectively modify lexical choice, syntax and discourse structure within the same language~\cite{wahle-etal-2024-paraphrase}. This distinction is important for both evaluation and deployment. Canonical benchmark questions often follow standardized conventions and may also be familiar to models through pre-training~\cite{oren2024proving,deng-etal-2024-investigating}. Real users, by contrast, can express equivalent problems and queries in substantially different ways. A difficulty estimator learned only from canonical benchmark wording may therefore fail to generalize even when the underlying reasoning problem remains unchanged.

We investigate whether LLMs encode the same difficulty signal when a task is expressed using different words. Using the AMC subset of E2H, containing 3,975 English-language problems with human-derived difficulty scores, we generate ten paraphrases per problem, yielding 43,725 formulations. We extract residual-stream activations at every layer from eight instruction-tuned models and train linear Ridge probes to compare within-wording prediction and transfer between originals and paraphrases.

We find that difficulty remains strongly decodable across all four train--test conditions (Original $\rightarrow$ Original, Original $\rightarrow$ Paraphrase, Paraphrase $\rightarrow$ Original, and Paraphrase $\rightarrow$ Paraphrase), but probes trained on paraphrases generalize better to original questions than original-trained probes do to paraphrases. 
We examine probe transfer across semantic and lexical similarity groups, focusing on paraphrases that remain semantically close to the original while differing substantially in wording. 
We then compare answer accuracy on these paraphrases and their corresponding originals using self-consistency~\cite{wang2023selfconsistency} to assess whether the probe-transfer gap is accompanied by changes in task performance.
We also inspect individual probe predictions to determine whether paraphrasing changes the scale of estimated difficulty, beyond the ordering measured by rank correlation.
Finally, because familiarity with canonical items is a possible explanation, we use controlled fine-tuning to test whether explicit benchmark exposure alters the transfer pattern.

This study provides the first systematic analysis of difficulty-probe transfer across paraphrases. We release the ten-paraphrase extension of the E2H AMC subset and the corresponding probe outputs to support further research.

\section{Related Work}
\label{sec:related-work}

We review prior work on how difficulty is estimated and encoded in LLMs, on robustness to wording and style in IR and LLM evaluation, on probing and representation transfer, and on benchmark exposure.

\subsection{Difficulty Estimation and Encoding}
\label{sec:bg-difficulty}

Benchmark difficulty can be estimated from human response patterns or from the success rates of a population of models~\cite{10.3389/fpsyg.2016.01422,rodriguez-etal-2021-evaluation}. E2H-Bench standardizes such instance-level difficulty labels across mathematics, programming, and reasoning datasets, enabling analyses of how model performance and generalization vary with difficulty~\cite{ding2024easyhardbench}. On its AMC subset, human-derived difficulty has been shown to be linearly decodable from residual-stream representations across layers and model scales~\cite{lugoloobi2025llmsencodedifficultproblems}. This signal also transfers across 20 translations of the same problems: earlier representations support stronger cross-language transfer, whereas later representations yield better predictions when training and evaluation use the same language~\cite{civelli-etal-2026-shared}. 

A related problem arises in information retrieval, where query performance prediction (QPP)~\cite{carmel2010estimating} aims to estimate retrieval effectiveness based on the system and corpus without relevance judgments~\cite{10.1145/3331184.3331253}, increasingly using LLMs~\cite{meng2025query}. Although QPP targets ranker effectiveness rather than human-perceived problem difficulty~\cite{hauff2010comparison}, both settings share the same sensitivity to how an underlying request is worded~\cite{culpepper2021topic}. QPP distinguishes the underlying information need from the particular query used to express it: different queries can represent the same need while producing different retrieval outcomes, and considering multiple variants changes how prediction methods should be evaluated~\cite{10.1145/3404835.3463270}.

\subsection{Robustness to Wording and Style}
\label{sec:bg-robustness}

Meaning-preserving variation is a longstanding robustness concern in information retrieval. Different queries can express the same information need, a phenomenon captured by collections with query variability such as UQV100~\cite{bailey2016uqv100}, yet retrieval pipelines exhibit substantial effectiveness differences across semantics-preserving query variants~\cite{10.1007/978-3-030-99736-6_27}. More recent work extends this concern to retrieval-augmented generation, where QPP can be used to select among semantically equivalent variants~\cite{jang2026askmattersadaptiverag}. Importantly, the query variant that maximizes retrieval effectiveness does not necessarily produce the best generated answer~\cite{10.1145/3805712.3808571}. As LLMs increasingly serve as core components in search, reranking, and adaptive RAG pipelines, understanding whether their internal difficulty signals remain stable under rewording directly informs the robustness of LLM-based IR systems~\cite{jeong-etal-2024-adaptive,baek-etal-2025-probing}.

A similar sensitivity appears in LLM benchmark evaluation. Changes in prompt format and benchmark presentation can alter absolute scores and model rankings~\cite{alzahrani-etal-2024-benchmarks}, while writing style can systematically affect performance across tasks and model families~\cite{truong-etal-2025-persona}. More directly, evaluations across multiple benchmarks and paraphrased versions have found that absolute effectiveness often decreases under reformulation even when relative model rankings remain comparatively stable~\cite{lunardi2025robustness}. In mathematical reasoning specifically, Zhou et al.~\cite{zhou-etal-2024-paraphrase} show that changing a problem's surface form can markedly alter its solvability by LLMs, and exploit multiple paraphrases to improve reasoning accuracy via self-consistency. Semantically preserving prompt variations have also been studied through adversarial paraphrasing, where performance degradation is associated with changes in the prompt's embedding-space representation~\cite{fu-barez-2025-question}. This literature primarily measures robustness through model outputs. We complement it by examining whether problem difficulty remains linearly recoverable across the same kinds of variation.

\subsection{Probing and Representation Transfer}
\label{sec:bg-probing}

Probing classifiers test whether a property can be predicted from frozen model representations using a restricted predictor, such as a linear model~\cite{belinkov-2022-probing}. Strong probe performance indicates that the property is linearly recoverable, but does not by itself establish that the model uses that information causally. Cross-condition transfer provides a stricter test: a probe learned from one formulation must retain its predictive power when applied to another without being refitted~\cite{chi-etal-2020-finding,marks2024the}. Nevertheless, successful transfer should still be interpreted as compatibility with a shared linear decoder rather than proof that the underlying representations are identical. We therefore distinguish within-formulation decodability from cross-formulation transfer and support the probe results with analyses of benchmark performance and wording similarity.

\subsection{Benchmark Exposure}
\label{sec:bg-exposure}

Canonical benchmark items may be represented differently because they follow standardized conventions or because related content appeared during model training. Prior work has developed statistical tests for detecting test-set contamination in black-box language models~\cite{oren2024proving}, while studies of fine-tuned models show that memorization depends strongly on the task and training setting~\cite{zeng-etal-2024-exploring}. Our controlled-exposure experiment does not attempt to establish whether the evaluated models encountered E2H-Bench items during pre-training. Instead, it tests whether explicitly fine-tuning models on different forms of the benchmark produces corresponding changes in the decodable difficulty signal.

\section{Methodology}
\label{sec:methodology}

We build a ten-paraphrase extension of the AMC subset of E2H-Bench, extract layer-wise activations from eight LLMs, and train linear probes under four transfer conditions. We then measure benchmark performance, paraphrase similarity, and the effect of controlled benchmark exposure.
The data and code needed to reproduce our experiments are available at: \url{https://github.com/riccardolunardi/query-difficulty}.

\subsection{Data and Paraphrase Generation}
\label{sec:data}

We build our probing dataset from the AMC subset of E2H-Bench~\cite{ding2024easyhardbench}. It contains 3,975 English-language mathematics competition problems, each associated with a continuous difficulty score estimated from human response data using Item Response Theory (IRT)~\cite{10.3389/fpsyg.2016.01422,rodriguez-etal-2021-evaluation}. We treat this score as the ground-truth difficulty of the underlying mathematical problem and keep it fixed across all alternative wordings. We adopt E2H-Bench AMC rather than standard QPP collections with query variations (e.g., UQV100~\cite{bailey2016uqv100}) for two methodological reasons. First, labels in QPP benchmarks measure retrieval effectiveness that depends on the system and corpus (e.g., AP or nDCG), which legitimately varies across query variants rather than defining a fixed intrinsic difficulty target. Second, classic collections with query variability contain only 50--100 underlying topics, which is insufficient to fit and validate high-dimensional linear probes over LLM residual streams without severe overfitting. By contrast, E2H-Bench AMC provides 3,975 items with IRT labels independent of any retrieval system and enables direct comparison with prior studies on difficulty probing~\cite{lugoloobi2025llmsencodedifficultproblems,civelli-etal-2026-shared}.

For each problem, we generate ten English paraphrases with \texttt{gpt-5-2025-08-07}. The generation prompt asks for ten unique reformulations that preserve the original meaning, avoid negations, and retain the original question structure. Outputs are required to follow a numbered format and are automatically parsed; generations that do not contain exactly ten valid entries are retried. The resulting dataset contains 43,725 texts: 3,975 originals and 39,750 paraphrases. We denote the original wording by $O$ and its ten paraphrases by $P_1,\ldots,P_{10}$. Here, the index $i\in\{1,\ldots,10\}$ simply denotes the position in the numbered generation output rather than distinct paraphrase types, so each $P_i$ represents one of ten reformulations of the same problem. The complete prompt is available in our repository.

\subsection{Models}
\label{sec:models}

We analyze eight instruction-tuned LLMs spanning approximately one to nine billion parameters: gemma-2-2b-it and gemma-2-9b-it~\cite{gemma2report}; Llama-2-7b-chat-hf~\cite{touvron2023llama2}; Llama-3.2-1B-Instruct, Llama-3.2-3B-Instruct, and Llama-3.1-8B-Instruct~\cite{grattafiori2024llama3}; Mistral-7B-Instruct-v0.1~\cite{jiang2023mistral}; and Qwen3-8B~\cite{yang2025qwen3}. We select this set of models to cover multiple families and parameter scales while maintaining direct comparability with prior studies on difficulty probing~\cite{lugoloobi2025llmsencodedifficultproblems,civelli-etal-2026-shared}.

Each problem wording is formatted using the model's chat template and we run the frozen model in evaluation mode and extract the post-block residual-stream activation at every transformer layer. For each layer, we retain the activation of the final non-padding prompt token, yielding one vector $\mathbf{h}_{\ell}(x)\in\mathbb{R}^{d}$ for wording $x$ at layer $\ell$. Activations are computed in half precision using TransformerLens~\cite{nanda2022transformerlens}.

\subsection{Difficulty Probing and Transfer}
\label{sec:probing}

Linear probes are widely used to test whether a target property is linearly recoverable from intermediate model representations~\cite{alain2017understanding,hewitt-manning-2019-structural}.
We follow prior work using layer-wise Ridge regression probes to predict continuous attributes from LLM residual-stream activations~\cite{gurnee2024language}. For each model and layer, we train a probe to predict the E2H difficulty score from the residual representation. We select the Ridge regularization strength from $\{10,100,1000\}$ by maximizing mean Spearman $\rho$ on the validation split, then evaluate the selected probe on the held-out test problems. Problems are randomly divided into 70\% train, 15\% validation and 15\% test splits. The row indices are sampled once and reused for every wording pair and every layer, preventing an original problem from appearing in training while one of its paraphrases appears in testing. All reported results use the held-out test problems.
We evaluate four transfer conditions:
\begin{itemize}
    \item \textbf{Original $\rightarrow$ Original}: train and test on $O$;
    \item \textbf{Original $\rightarrow$ Paraphrase}: train on $O$, test separately on each $P_j$, and average over the ten test paraphrases;
    \item \textbf{Paraphrase $\rightarrow$ Original}: train separately on each $P_i$, test on $O$, and average over the ten training paraphrases;
    \item \textbf{Paraphrase $\rightarrow$ Paraphrase}: train on each $P_i$ and test on each $P_j$, for $i,j\in\{1,\ldots,10\}$, and average the resulting 100 combinations.
\end{itemize}
For each condition, we first average the relevant paraphrase-pair correlations at each layer, then select the best-performing layer from these condition averages. The aggregation treats the ten paraphrase indices as repeated realizations of the same experimental condition, meaning that training or testing on each $P_i$ corresponds to repeating the experiment across ten generated paraphrased formulations. Preliminary analyses show little variation among individual $P_i\rightarrow P_j$ pairs, with $P_1$ remaining slightly closer to $O$, and $P_2,\ldots,P_{10}$ exhibiting nearly identical transfer behavior, as shown in Figure~\ref{fig:transfer-all}.

Our primary metric is Spearman's rank correlation $\rho$ between predicted and ground-truth difficulty: Spearman $\rho$ captures ordinal agreement rather than absolute scale, making it well-suited for difficulty estimation where relative ordering is more meaningful than precise calibration.

\subsection{Benchmark Performance}
\label{sec:benchmark-performance}

To determine whether the differences in probe performance are also reflected in model performance, we benchmark the same eight models on the original and paraphrased E2H problems. Each prompt asks the model to solve the problem step by step and provide a clearly delimited final answer. We use the same prompt template for every wording.

We use self-consistency~\cite{wang2023selfconsistency} to reduce the influence of randomness in chain-of-thought generation when comparing wordings. We select the majority final answer from eight responses per wording, sampled with temperature 0.7 and top-$p=0.95$. Accuracy is measured against the ground-truth answer. Table~\ref{tab:accuracy_by_variant_and_model} restricts the paired comparison to 1,467 problems with at least one high-BERTScore/low-Levenshtein paraphrase (Section~\ref{sec:similarity}).
For each retained problem, we average accuracy over qualifying paraphrases and compare it with accuracy on the corresponding original.

\subsection{Semantic and Lexical Similarity}
\label{sec:similarity}

We quantify the change from each original to each paraphrase using two complementary measures. BERTScore F1~\cite{zhang2020bertscore} captures semantic similarity through contextual token representations, whereas normalized Levenshtein similarity measures character-level surface-form overlap. We compute the latter using the RapidFuzz library\footnote{\url{https://github.com/rapidfuzz/RapidFuzz}} by subtracting the normalized Levenshtein distance from one. The resulting score ranges from 0 to 1, with higher values indicating more similar wording. We divide each measure into low, medium, and high empirical tertiles (baseline-rescaled BERTScore F1: low $\le 0.300$, high $> 0.498$; normalized Levenshtein similarity: low $\le 0.575$, high $> 0.674$). For the analysis, we retain only pairs assigned to the low or high tertile for both measures and exclude pairs falling in the middle tertile for either measure. This creates a buffer between the compared groups and focuses the analysis on clearly separated similarity levels. We analyze probe transfer across all four joint groups. For accuracy, we focus on the high-BERTScore/low-Levenshtein subset, which targets paraphrases that remain semantically close while differing substantially in wording.

For similarity-restricted probing, different problems may have different available paraphrases. Because these subsets may be too small to support the complete $10\times10$ design, we collapse qualifying paraphrases into a single condition. We use $P_1$ when it satisfies the required similarity bounds; otherwise, we choose the first available qualifying paraphrase in the order $P_2,\ldots,P_{10}$. This deterministic fallback yields at most one paraphrase per problem and avoids giving problems with more qualifying variants greater weight.

\subsection{Controlled Benchmark Exposure}
\label{sec:exposure}

We use controlled fine-tuning as a robustness test for the possibility that canonical benchmark exposure contributes to the difference between original and paraphrased representations. This experiment covers Llama-3.2-1B-Instruct, Llama-3.2-3B-Instruct, and Qwen3-8B. Problems are partitioned by identifier into an 80\% exposure set and a disjoint 20\% evaluation set.

For each model, we compare an unmodified control checkpoint with three exposure conditions: (i) the original question and answer, (ii) the original question, full solution, and answer, and (iii) a paraphrased question with the original full solution and answer.
We compare the exposure formats using a common target token budget rather than an equal number of problems. For each model, we define the reference budget as the smallest total token count among the three complete non-control datasets and evaluate targets of $0.25$, $0.5$, $1$, and $2$ times this budget. Token counts are computed from the serialized question, solution where present, and answer before training truncation. Records are sampled deterministically with seed 42 to stay within the target, subject to the available data. Thus, the dose denotes a dataset-selection target, not the number of training passes or the exact number of tokens processed after truncation.

Models are fully fine-tuned for one epoch using next-token prediction over the complete exposure sequence, a learning rate of $2\times10^{-5}$, batch size 1 and maximum sequence length 2,048. We repeat layer-wise probing on the held-out originals and paraphrases, fitting new probes for each checkpoint with identical problem-level splits across exposure conditions. The experiment is intended to test whether controlled exposure changes the observed difficulty signal under these specific interventions: it is not used as a detector of unknown pre-training contamination.

\section{Results}
\label{sec:results}

\subsection{Asymmetric Transfer of Difficulty Representations}
\label{sec:results-transfer}

\begin{figure}[tb]
    \centering
    \includegraphics[width=\textwidth]{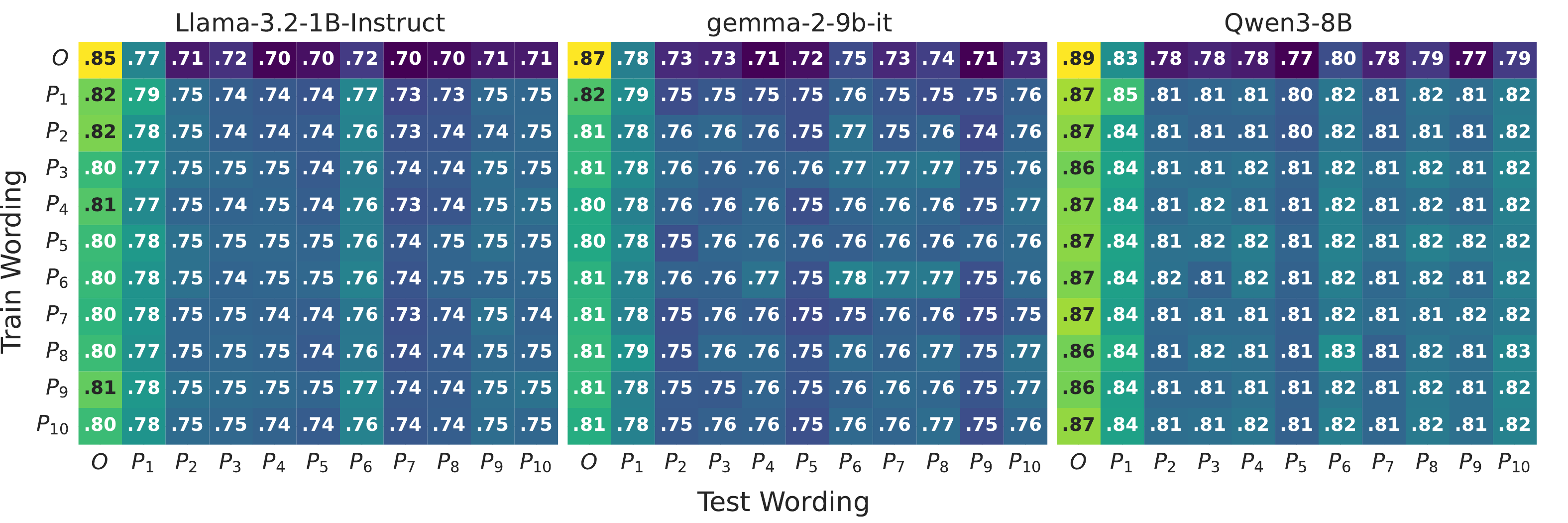}
    \caption{Best-layer Spearman correlation between probe-predicted and ground-truth difficulty for all training and test paraphrases in three representative models.}
    \label{fig:transfer-all}
\end{figure}

Figure~\ref{fig:transfer-all} reports the best-layer Spearman correlation for every combination of training and test paraphrase. Rows indicate the wording used to train the probe and columns the wording used at test time. Due to space constraints, we show three representative models from the eight evaluated, as the remaining models exhibit the same qualitative transfer pattern.
The pattern is consistent across the ten paraphrases: probes evaluated on the original question obtain higher correlations than probes evaluated on a paraphrase, while the individual paraphrase-to-paraphrase combinations are comparatively similar to one another (with $P_1$ remaining only slightly closer to $O$), which justifies aggregating them into the four summary conditions below. 

\begin{figure}[tb]
    \centering
    \includegraphics[width=\textwidth]{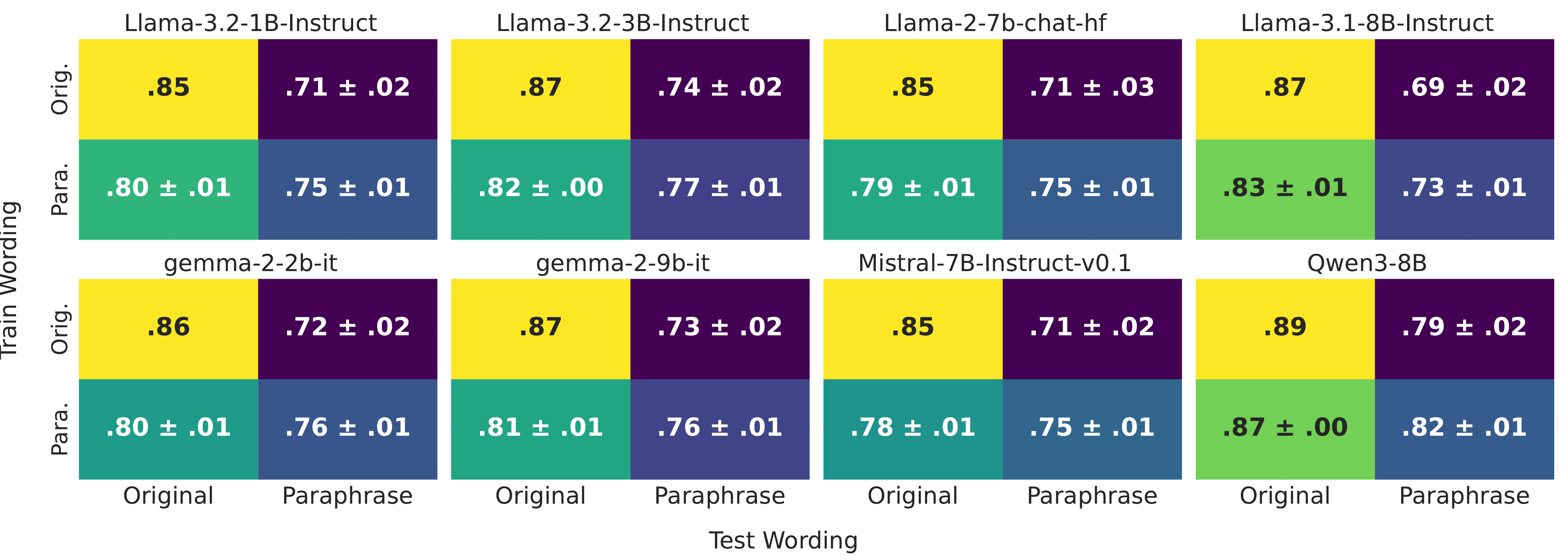}
    \caption{Aggregated best-layer Spearman correlation for the four original/paraphrase transfer conditions in all eight models.}
    \label{fig:transfer-aggregated}
\end{figure}

Figure~\ref{fig:transfer-aggregated} summarizes the four transfer conditions for the eight models. We average the relevant paraphrase-pair correlations at each layer and then report the best layer for each condition. Paraphrase cells show the mean and standard deviation at that layer, describing variation across paraphrases.
Difficulty remains linearly decodable in every model and condition, but the four conditions are not equivalent. We assessed differences between transfer conditions using two-sided, null-centered bootstrap tests with 10,000 resamples of paraphrase identities, using the same sampled identities across conditions. All six pairwise comparisons were statistically significant for every model after Holm correction within each model ($p_{\mathrm{adj}}<0.001$). Original $\rightarrow$ Original is the strongest condition for all eight models. Best-layer Spearman correlations range from $0.69$ to $0.89$ across conditions: Original $\rightarrow$ Original reaches $\rho=0.85$--$0.89$, whereas Original $\rightarrow$ Paraphrase falls to $0.69$--$0.79$. Across these conditions, Llama-3.1-8B yields the lowest correlations when evaluated on paraphrases, while Qwen3-8B yields the highest correlations in all four conditions.

The performance degradation is asymmetric. Probes trained on paraphrases and evaluated on originals reach $0.78$--$0.87$, only about $0.05$ below Original $\rightarrow$ Original on average. In the reverse direction, Original $\rightarrow$ Paraphrase is about $0.09$ below Paraphrase $\rightarrow$ Original. Paraphrase $\rightarrow$ Paraphrase also consistently exceeds Original $\rightarrow$ Paraphrase, although by a smaller margin of approximately $0.04$. Thus, the result is not simply that cross-formulation transfer is weaker than within-formulation prediction. Rather, evaluation on paraphrased questions is consistently harder, while a decoder learned from a paraphrased version transfers comparatively well to the canonical wording.

These results support the conclusion that paraphrasing does not remove the encoded difficulty signal: substantial rank correlation remains even when training and test wordings differ. At the same time, the signal is not formulation-invariant, since meaning-preserving reformulations produce systematic and model-consistent changes in decodability. One possible explanation is that canonical wording provides standardized lexical or structural cues that make difficulty easier to recover. 

\begin{figure}[tb]
    \centering
    \includegraphics[width=1\textwidth]{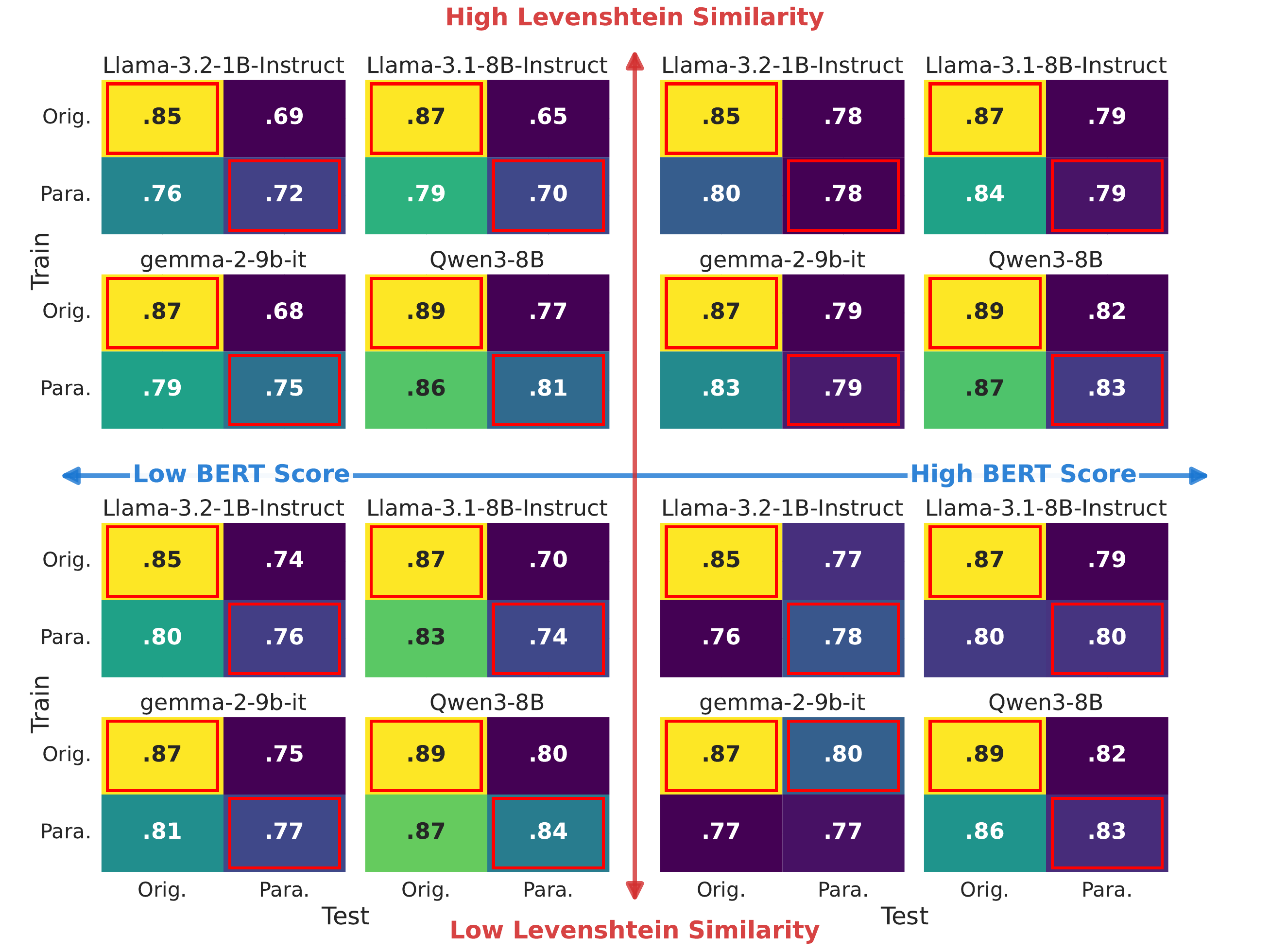}
    \caption{Best-layer transfer across joint semantic and lexical similarity groups for four representative models. Tertile cutoffs: BERTScore F1 $\le 0.300$ and $> 0.498$; Levenshtein $\le 0.575$ and $> 0.674$.}
    \label{fig:similarity-transfer}
\end{figure}

To test whether the transfer gap is driven primarily by paraphrases that drift from the original meaning, we repeat the probing analysis within joint BERTScore and normalized Levenshtein similarity groups. 
For readability, Figure~\ref{fig:similarity-transfer} reports results for four of the eight models. The remaining models are omitted because their transfer matrices exhibit the same patterns across similarity groups and lead to the same conclusions.
The horizontal compass axis varies BERTScore and the vertical axis varies normalized Levenshtein similarity. Each quadrant contains the Original/Paraphrase train--test matrices for the four displayed models in that joint similarity group. The Original $\rightarrow$ Original value remains constant across groups because the original problems and probe are unchanged, whereas the other cells are recomputed using the paraphrases available in each group.

The high-BERTScore/low-Levenshtein group provides the strongest robustness test: the mathematical meaning remains close to the original while the surface wording changes substantially. In this group, Original $\rightarrow$ Paraphrase reaches $0.77$--$0.82$ for the four models shown. For the models displayed in Figure~\ref{fig:transfer-aggregated}, this is an improvement of $0.03$--$0.10$ over the unrestricted paraphrase average. Paraphrase $\rightarrow$ Paraphrase remains strong at $0.77$--$0.83$, while Paraphrase $\rightarrow$ Original reaches $0.76$--$0.86$. Semantic preservation therefore attenuates the transfer loss, particularly for probes trained on original questions. Nevertheless, Original $\rightarrow$ Paraphrase remains below Original $\rightarrow$ Original for every model. The sensitivity observed in the main analysis is thus not explained solely by semantic drift: it persists even for paraphrases that are semantically close but lexically different.

\subsection{Benchmark Performance under Paraphrasing}
\label{sec:results-benchmark-performance}

Table~\ref{tab:accuracy_by_variant_and_model} compares self-consistency accuracy on 1,467 original questions with average accuracy over their qualifying high-BERTScore/low-Levenshtein paraphrases. This subset focuses the comparison on semantically close reformulations with different wording. 
Paraphrasing produces a small decrease for most of the evaluated models, although the effect is neither universal nor large. Llama-3.1-8B shows the largest absolute decrease, at 3.6 percentage points, whereas Gemma-2-9B shows a slight increase. Thus, within this subset, the differences in probe performance observed in Section~\ref{sec:results-transfer} do not translate into a large and uniform collapse in task accuracy.

\begin{table}[tb]
\centering
\setlength{\tabcolsep}{6pt}
\caption{Self-consistency accuracy on the high-BERTScore/low-Levenshtein subset of 1,467 problems. Paraphrase accuracy is averaged over qualifying variants per problem, then across problems. $\Delta$ is the paired difference with a 95\% bootstrap CI; stars mark Holm-corrected significance (\textsuperscript{*}$p<0.05$, \textsuperscript{***}$p<0.001$).}
\label{tab:accuracy_by_variant_and_model}
\begin{tabular}{@{}lrr@{\hspace{1.2em}}rc@{}}
\toprule
& \multicolumn{2}{c}{Accuracy} & \multicolumn{2}{c}{Paired difference} \\
\cmidrule(lr){2-3} \cmidrule(lr){4-5}
Model & Original & Paraphrase & \multicolumn{1}{c}{$\Delta$} & 95\% CI \\
\midrule
Llama-3.2-1B-Instruct    & 0.074 & 0.050 & $-0.024$\textsuperscript{***} & $[-0.034,\,-0.014]$ \\
Llama-3.2-3B-Instruct    & 0.202 & 0.173 & $-0.029$\textsuperscript{***} & $[-0.042,\,-0.016]$ \\
Llama-2-7b-chat-hf       & 0.020 & 0.014 & $-0.007$\textsuperscript{*}\phantom{\textsuperscript{**}} & $[-0.012,\,-0.002]$ \\
Llama-3.1-8B-Instruct    & 0.211 & 0.175 & $-0.036$\textsuperscript{***} & $[-0.049,\,-0.023]$ \\
gemma-2-2b-it            & 0.017 & 0.017 & $+0.000$\phantom{\textsuperscript{***}} & $[-0.006,\,+0.006]$ \\
gemma-2-9b-it            & 0.125 & 0.128 & $+0.003$\phantom{\textsuperscript{***}} & $[-0.010,\,+0.016]$ \\
Mistral-7B-Instruct-v0.1 & 0.020 & 0.013 & $-0.007$\phantom{\textsuperscript{***}} & $[-0.014,\,+0.001]$ \\
Qwen3-8B                 & 0.410 & 0.398 & $-0.012$\phantom{\textsuperscript{***}} & $[-0.025,\,-0.000]$ \\
\bottomrule
\end{tabular}
\end{table}

\subsection{Probe-Predicted Difficulty Beyond Rank Correlation}
\label{sec:results-calibration}

\begin{figure}[t]
    \centering
    \includegraphics[width=\textwidth]{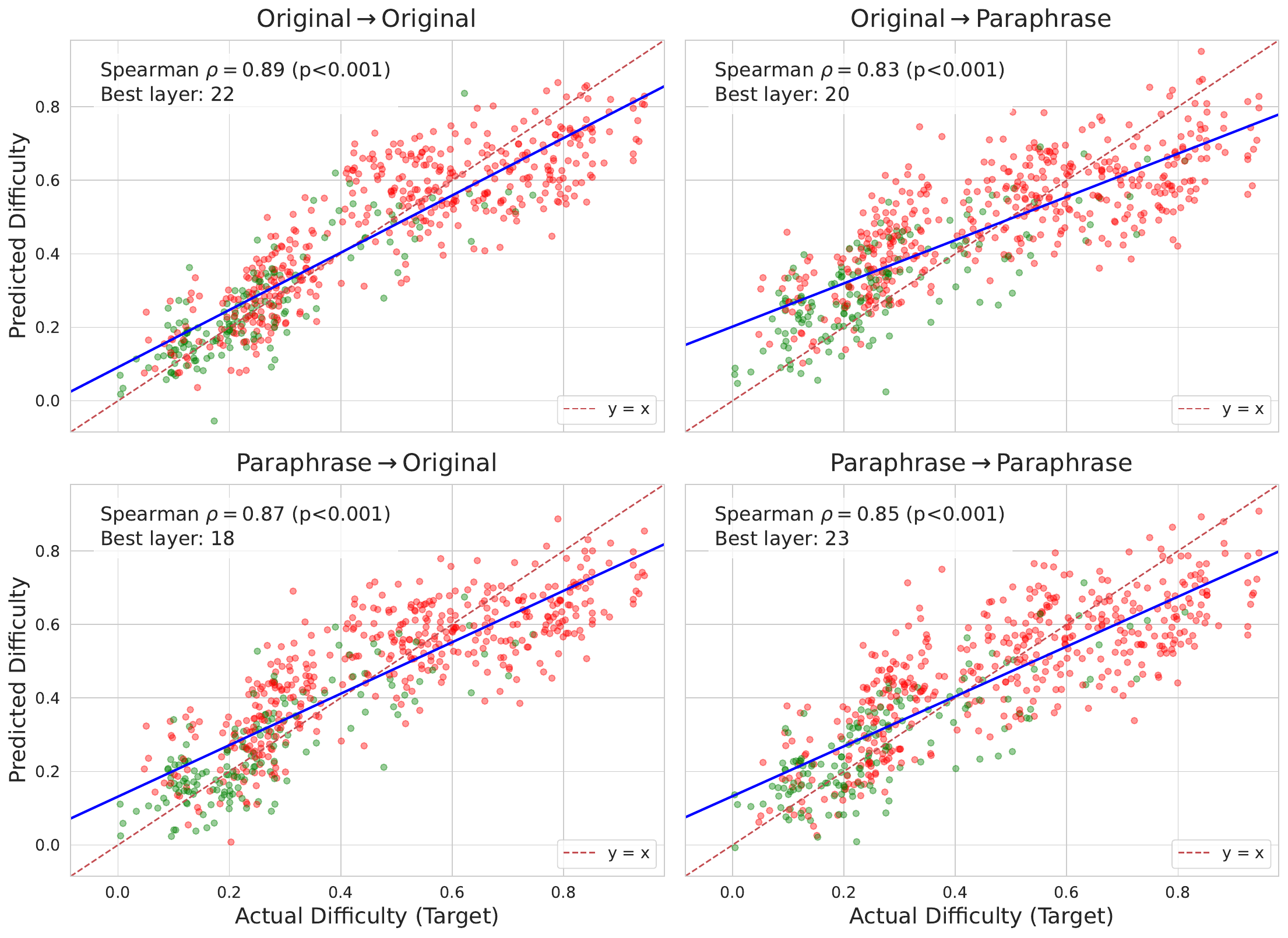}
    \caption{Probe-predicted versus ground-truth difficulty for Qwen3-8B using $O$ and $P_1$. Green and red points indicate problems answered correctly and incorrectly, respectively. The dashed line represents perfect calibration, while the solid line is a linear fit to the predictions. Each panel uses the best layer for the corresponding train--test condition.}
    \label{fig:predicted-actual-qwen}
\end{figure}

Spearman correlation measures whether the probe preserves the ordering of problems, but it does not show whether the predicted difficulty values are calibrated to the scale of the ground-truth labels. Figure~\ref{fig:predicted-actual-qwen} therefore compares probe-predicted and ground-truth difficulty for Qwen3-8B using only the original wording and $P_1$. Each of the four train--test conditions is shown at its best-performing layer.

Although the predictions remain positively associated with ground-truth difficulty in every condition, the fitted slopes are consistently smaller than one. For Qwen3-8B, the slope is approximately $0.78$ for Original $\rightarrow$ Original and ranges from $0.59$ to $0.70$ in the conditions involving $P_1$. The positive intercepts and shallow slopes indicate compression toward the middle of the difficulty scale: the probe tends to overestimate the easiest problems and underestimate the hardest ones. The same qualitative pattern appears for all the other tested models.

Correct answers are concentrated more strongly among problems with lower ground-truth and probe-predicted difficulty, whereas incorrect answers become more frequent toward the difficult end of the scale. This links the decoded difficulty signal to benchmark performance, although the two outcome classes are not perfectly separated.

The stronger compression in the paraphrase conditions is consistent with the reduced transfer correlations, but it captures a different aspect of the prediction error. Paraphrasing affects not only which problems are ranked correctly, but also the spread of the decoded difficulty scores.

\subsection{Controlled Exposure as a Robustness Check}
\label{sec:results-exposure}

\begin{figure}[t]
    \centering
    \includegraphics[width=\textwidth]{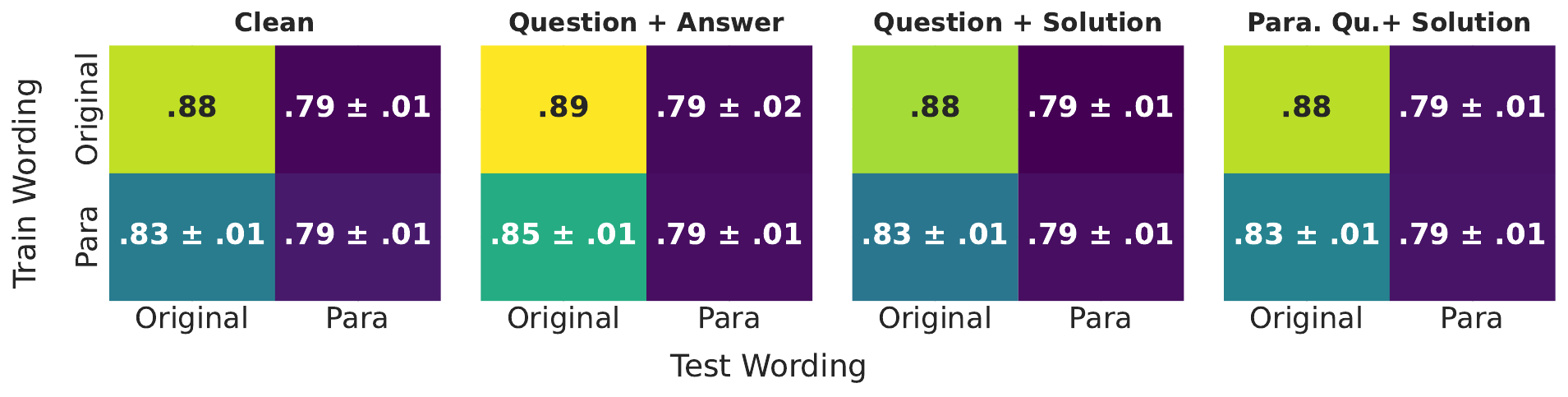}
    \caption{Best-layer Spearman correlation for Qwen3-8B across the control and three controlled-exposure formats at dose $1$. Each matrix uses probe training wording as rows and test wording as columns.}
    \label{fig:exposure-transfer}
\end{figure}

Finally, we test whether explicit exposure to benchmark content substantially changes the decodable difficulty signal. Figure~\ref{fig:exposure-transfer} reports the four transfer conditions for Qwen3-8B under the unmodified control and the three exposure formats at dose $1$, corresponding to the reference token-budget target.

Correlations remain similar across exposure formats. Original $\rightarrow$ Original ranges from $0.88$ to $0.89$, Original $\rightarrow$ Paraphrase remains approximately $0.79$, Paraphrase $\rightarrow$ Original ranges from $0.83$ to $0.85$, and Paraphrase $\rightarrow$ Paraphrase remains approximately $0.79$. This qualitative pattern holds at doses $0.25$, $0.5$, and $2$ and for Llama-3.2-1B-Instruct and Llama-3.2-3B-Instruct. We therefore show Qwen3-8B at dose $1$ as a representative example. Across the three models, we observe neither a monotonic effect of increasing the target budget nor a consistent advantage for any exposure format.

The original transfer pattern is preserved: Original $\rightarrow$ Original remains the strongest condition, transfer from paraphrases to originals remains stronger than transfer in the opposite direction, and evaluation on paraphrases remains weaker. Inspection of the prediction scatter plots leads to the same conclusion as Section~\ref{sec:results-calibration}: predictions remain positively associated with benchmark difficulty but are compressed toward the middle of the scale, with correct answers concentrated more strongly among lower-difficulty problems. We omit these scatter plots because they are visually similar to Figure~\ref{fig:predicted-actual-qwen}.

Within these interventions, controlled exposure neither removes the decodable difficulty signal nor makes it formulation-invariant. Because evaluation problems are disjoint from exposure data and probes are retrained for each checkpoint, stable correlations indicate similar recoverability after fine-tuning; they do not establish that the underlying representations are unchanged. The experiment also cannot rule out familiarity with individual benchmark items acquired during pre-training.

\section{Implications, Limitations, and Conclusions}
\label{sec:conclusion}
We investigated whether LLM representations of problem difficulty are robust to meaning-preserving changes in wording. Using 3,975 mathematical problems, ten paraphrases per problem, and eight instruction-tuned models, we compared linear difficulty probes across four original/paraphrase training and evaluation conditions. Difficulty remains strongly decodable under reformulation, but the signal is not formulation-invariant. Probes evaluated on paraphrases are consistently weaker, and transfer is asymmetric: probes trained on paraphrases generalize comparatively well to the original, while the reverse direction incurs a larger loss. Restricting the analysis to semantically close but lexically different paraphrases reduces, but does not remove, this gap. On the high-BERTScore/low-Levenshtein subset, changes in answer accuracy are modest and model-dependent, while controlled-exposure interventions preserve the transfer pattern.

These results matter whenever instance-level difficulty estimates are used to build evaluation subsets, compare systems by difficulty band, or allocate inference compute~\cite{10.1145/3477495.3531766}. Estimates derived only from canonical wording may reflect benchmark-specific phrasing rather than the reasoning demands of the problem, so evaluations should report performance and difficulty over multiple meaning-preserving versions of each item~\cite{lunardi2025robustness}. This applies directly to information retrieval, where equivalent formulations of an information need are query variations and LLMs are increasingly used for QPP, reranking, and adaptive RAG~\cite{meng2025query,jang2026askmattersadaptiverag}. If estimated query difficulty controls retrieval depth, reranking, or model routing, formulation sensitivity may cause equivalent requests to receive different resources. We do not evaluate such a pipeline, but our controlled testbed identifies a failure mode that difficulty-aware IR systems should test.

Our findings are limited to English-language competition mathematics from a single benchmark and may not generalize to other domains, task formats, model families (including math-specialized architectures), or scales. All paraphrases rely on a single generation procedure using one proprietary model, which restricts reproducibility and requires verification with open-source alternatives. Furthermore, we did not manually verify that every reformulation preserves the underlying mathematical content, and we kept the E2H label fixed across formulations even though wording can, in principle, alter the difficulty experienced by a human reader. Future work should therefore incorporate human-validated and naturally written reformulations alongside open-source generators, explicitly test whether wording shifts human-perceived difficulty, broaden the scope across domains and models, and run a larger controlled-exposure study.

\begin{credits}
\subsubsection{\ackname} This work was supported in part by the ESF+ 2021/2027 Regional Program of the Autonomous Region Friuli Venezia Giulia (PPO 2023, Program No.~22/23 -- LINE A: PhD programmes), by an Australian Research Council (ARC) Future Fellowship Project (Grant No. FT240100022), and by the Swiss National Science Foundation (SNSF), Switzerland under contract number CRSII5\_205975.

\subsubsection{\discintname}
The authors have no competing interests to declare that are relevant to the content of this article.
\end{credits}

\clearpage
\bibliographystyle{splncs04}
\bibliography{references}

\end{document}